\documentclass{article}

\usepackage[T1]{fontenc}
\usepackage{microtype}
\DisableLigatures[?,-]{encoding = *, family = tt*}
\usepackage[scaled=0.86]{inconsolata}
\usepackage{graphicx}
\usepackage{booktabs}
\usepackage[hyperfootnotes=false]{hyperref}
\usepackage{xurl}
\usepackage{amsmath}
\usepackage{amssymb}
\usepackage{mathtools}
\usepackage{xcolor}
\usepackage{array}
\usepackage{tabularx}
\usepackage{listings}
\usepackage{placeins}

\usepackage[preprint]{icml2026}

\usepackage[capitalize,noabbrev]{cleveref}
\crefname{appendix}{Appendix}{Appendices}
\crefname{lstlisting}{Listing}{Listings}

\definecolor{opalBg}{HTML}{F8FAFC}
\definecolor{opalBorder}{HTML}{CBD5E1}

\newcommand{\yes}{\checkmark}
\newcommand{\partly}{$\circ$}
\newcommand{\no}{--}

\icmltitlerunning{OpenPAL: An Open Pet and Animal Longitudinal Data Standard}

\begin{document}

\emergencystretch=1em

\twocolumn[
  \icmltitle{OpenPAL: An Open Pet and Animal Longitudinal Data Standard}

  \begin{icmlauthorlist}
    \icmlauthor{Mingcheng Zhu}{ox}
    \icmlauthor{Jinning Liang}{ox}
  \end{icmlauthorlist}

  \icmlaffiliation{ox}{University of Oxford, Oxford, United Kingdom}
  \icmlcorrespondingauthor{Mingcheng Zhu}{mingcheng.zhu@eng.ox.ac.uk}

  \icmlkeywords{Data Standard, Animal Health, Longitudinal Time Series, Reproducibility, Wearable Sensors, Bioacoustics}

  \vskip 0.3in
]

\printAffiliationsAndNotice{}

\begin{abstract}
Animal health and behaviour research is accumulating rich public wearable, bioacoustic, and clinical datasets, yet lacks a shared machine-learning data standard. Because each archive invents its own folder layout, identity rules, and split conventions, teams repeatedly rewrite fragile loading scripts while silent data flaws distort model evaluations. We introduce OpenPAL, an open, Parquet-native longitudinal data standard and Python toolchain that separates archival records from declarative machine-learning task rules. OpenPAL stores animal identities, study sessions, immutable native-rate signals, and annotations in linked tables, combining straightforward multi-dataset reuse with built-in quality, leakage, and licence checks. Applied across fifteen public companion-animal and livestock datasets spanning inertial sensors, bioacoustics, and activity logs, OpenPAL supports compact adapters, exports Croissant metadata, cuts multi-corpus script code by three-quarters in a three-corpus comparison, and adds 6\% validation overhead over native Parquet. Pooling three related canine vocalisation corpora shows that identical recordings and individual animals can be shared across releases. In a constructed four-breed task, removing exact duplicates leaves accuracy on one shared dog's test clips at 96\%, whereas identity-aware filtering lowers it to 46\%. Separately, signal hashing flags identical feline accelerometer segments carrying different behaviour labels missed by file checksums, and keeping observation counts halves daily activity error from 47\% to 22\%.
\end{abstract}

% ============================================================================
\section{Introduction}
\label{sec:intro}

Animal health and behaviour research is entering a multimodal, longitudinal era, with public datasets spanning wearable accelerometers, bioacoustic vocalisations, and clinical cohorts across companion animals and livestock. Unlike human clinical artificial intelligence or neuroimaging, which have converged around shared community formats, companion-animal and livestock health and behaviour research lacks a shared machine-learning data standard. Many public archives ship with custom folder trees, incompatible file naming schemes, and implicit split assumptions.

Without a shared contract, four basic properties remain implicit or inconsistent across datasets: subject identity certainty, the boundary between immutable raw signals and study annotations, observation completeness across repeated visits, and split or licence eligibility. This gap creates two coupled problems. Practically, teams write one-off parsing, loading, and splitting scripts for every new dataset, preventing code and benchmarks from transferring across studies. Scientifically, subtle data inconsistencies slip past ordinary file checks and single-dataset pipelines. Different behaviour labels such as \emph{Walk} and \emph{Trot} can sit on identical accelerometer waveforms with different file headers. Recordings from the same animal can appear across training and test splits of related audio libraries alongside differing licence declarations. Dropped daytime collar hours can also quietly turn into zero activity during downstream averaging.

Existing data standards do not fill this gap directly because animal machine learning sits between three separate traditions. Clinical event standards such as the Medical Event Data Standard (MEDS) \citep{arnrich2024meds,mcdermott2026meds} assume verified patient identifiers and sparse tabular records, treating continuous high-rate waveforms as secondary attachments. Neurophysiology, telemetry, and ecological formats such as NWB, BIDS, Movebank, and Camtrap DP organise recordings well within a single laboratory or deployment, yet do not support columnar cross-corpus deduplication, uncertain identity tiers, or declarative machine-learning task rules. General metadata descriptors such as Croissant and Frictionless document files passively without verifying signal-level or identity-level constraints.

\begin{figure*}[t]
  \centering
  \includegraphics[width=0.75\textwidth]{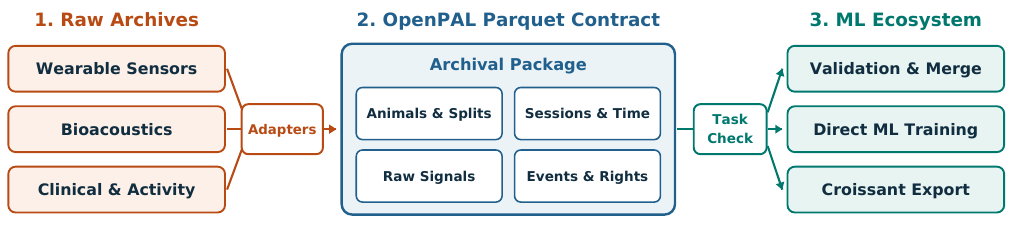}
  \vspace{-5pt}
  \caption{\textbf{Overview of the OpenPAL ecosystem.} Heterogeneous animal archives spanning wearable inertial sensors (CSV, MAT), bioacoustic clips (WAV, ZIP), and clinical or activity logs (RData, CSV) are converted once through compact adapters into a shared Parquet-native contract. The unified package links animals, sessions, raw signals, and events, enabling cross-dataset validation, declarative task checks, direct PyTorch or SQL loading, and MLCommons Croissant~1.0 export.}
  \label{fig:overview}
\end{figure*}

We introduce OpenPAL, the Open Pet and Animal Longitudinal Data Standard, version 0.1.1 (\cref{fig:overview}). Built natively on Apache Parquet, OpenPAL reflects animal data realities including primary high-rate waveforms, sparse clinical events, incomplete animal rosters, and multi-corpus reuse, separating archival records from downstream task eligibility. We make three contributions:
\begin{enumerate}
  \setlength{\itemsep}{2pt}
  \setlength{\parskip}{0pt}
  \item \textbf{The OpenPAL specification.} We define a tiered Parquet schema in \cref{sec:standard} and \cref{app:schema} decoupling animal identities, link certainty, study sessions, immutable signals with decoded hashes, overlapping or sparse events, observation counts, and task rules.
  \item \textbf{Reference toolchain and interoperability.} We release an Apache-2.0 Python package in \cref{sec:implementation} that provides typed validation, cross-corpus merging, provenance-aware commercial and research task checks, PyTorch split loading, and verified MLCommons Croissant~1.0 export.
  \item \textbf{Practical unification across fifteen public datasets.} We convert fifteen companion-animal and livestock datasets across inertial, acoustic, and clinical modalities in \cref{sec:validation}, demonstrating compact adapters, reusable loaders, a 75\% code reduction in a three-corpus comparison, and 6\% validation overhead while surfacing cross-corpus identity overlap, label inconsistencies, differing licences, and missing-minute bias.
\end{enumerate}

% ============================================================================
\section{Related Work}
\label{sec:related}

Existing work sits across two complementary layers of the research pipeline: domain data standards that define how clinical records and sensor streams are organised, and machine-learning dataset ecosystems that handle distribution, benchmarking, and data quality. \cref{tab:landscape} compares representative standards across storage, signal support, quality checks, and capabilities left to downstream layers.

\begin{table*}[t]
  \caption{\textbf{Capability matrix comparing clinical, neurophysiology, ecological, dataset-metadata, and animal-benchmark standards against OpenPAL.} Symbols: \yes\ = native or enforced, \partly\ = partial or via extension, and \no\ = outside core scope. OpenPAL intentionally reports gaps in ontology mapping, external adoption, and automated de-identification.}
  \label{tab:landscape}
  \vskip 0.02in
  \centering
  \scriptsize
  \renewcommand{\arraystretch}{0.91}
  \setlength{\tabcolsep}{2.4pt}
  \begin{tabularx}{\textwidth}{@{}>{\raggedright\arraybackslash}p{0.235\textwidth}*{9}{>{\centering\arraybackslash}X}@{}}
    \toprule
    \textbf{Standard / Ecosystem} & \textbf{Parquet Native} & \textbf{Native Signals} & \textbf{Longit.\ Events} & \textbf{Signal Hash} & \textbf{Conflict Check} & \textbf{Rights Check} & \textbf{Ontology Map} & \textbf{External Adopt.} & \textbf{De-ID Tool} \\
    \midrule
    MEDS, MEDS-DEV \& ACES \citep{arnrich2024meds,mcdermott2026meds,kolo2024medsdev,xu2025aces} & \yes & \partly & \yes & \no & \partly & \no & \yes & \yes & \no \\
    MIMIC-IV \citep{johnson2023mimiciv} & \partly & \no & \yes & \no & \no & \no & \yes & \yes & \yes \\
    Croissant \& Frictionless v2 \citep{akhtar2024croissant,fowler2018frictionless} & \yes & \partly & \no & \no & \no & \partly & \partly & \yes & \no \\
    HF Datasets / Cards \citep{lhoest2021datasets,gebru2021datasheets,pushkarna2022datacards} & \yes & \yes & \no & \no & \no & \partly & \no & \yes & \no \\
    NWB \citep{rubel2022nwb} & \no & \yes & \yes & \no & \no & \no & \partly & \yes & \no \\
    BIDS, Motion-BIDS \& Tethys \citep{gorgolewski2016bids,jeung2024motionbids,roch2016tethys} & \no & \yes & \yes & \no & \partly & \no & \partly & \yes & \partly \\
    Camtrap DP \& Movebank \citep{bubnicki2024camtrapdp,kays2022movebank} & \partly & \yes & \yes & \no & \no & \partly & \partly & \yes & \no \\
    BEBE, BEANS \& BirdSet \citep{hoffman2024bebe,hagiwara2023beans,rauch2025birdset} & \no & \yes & \partly & \no & \partly & \no & \no & \yes & \no \\
    \midrule
    \textbf{OpenPAL (ours)} & \yes & \yes & \yes & \yes & \yes & \yes & \no & \no & \no \\
    \bottomrule
  \end{tabularx}
\end{table*}

\subsection{Clinical, Veterinary, and Signal Data Standards}
\label{sec:rel_domain}

In human healthcare, MEDS \citep{arnrich2024meds,mcdermott2026meds} and its surrounding tools, including MEDS-DEV \citep{kolo2024medsdev}, ACES \citep{xu2025aces}, and fast data readers \citep{steinberg2024medsreader}, often built on resources such as MIMIC-IV \citep{johnson2023mimiciv}, established a minimal Parquet interface decoupling data preparation from event-stream modelling \citep{zhu2026eventstream}, cross-representation benchmarking \citep{chen2026crossrep}, and multi-condition adaptation across sparse clinical cohorts \citep{zhu2026rareicu}. In veterinary medicine, VeNom \citep{venom2024coding}, OMOP-Vet \citep{kwong2019omopvet}, VetCompass \citep{oneill2014vetcompass}, and the Dog Aging Project \citep{creevy2022dap} standardise diagnostic vocabularies and longitudinal clinical cohorts. Yet clinical event schemas assume verified patient identifiers and treat continuous waveforms as secondary attachments, while veterinary initiatives govern clinical coding rather than packaging raw wearable and acoustic files, splits, and duplicate checks.

Continuous animal monitoring has grown rapidly across wearable accelerometry and bioacoustics \citep{brown2013accelerometry,stowell2022bioacoustics}, supported by mature domain formats. NWB archives neurophysiology in HDF5 or Zarr \citep{rubel2022nwb}, BIDS and Motion-BIDS validate neuroimaging and wearable movement directories with tiered compliance \citep{gorgolewski2016bids,jeung2024motionbids}, and Movebank curates global telemetry and accelerometry \citep{kays2022movebank}. In ecology and acoustics, Darwin Core and Camtrap DP structure biodiversity occurrences and camera-trap deployments \citep{wieczorek2012darwincore,bubnicki2024camtrapdp}, while Tethys standardises passive acoustic metadata \citep{roch2016tethys}. These formats organise files cleanly inside a single laboratory or field deployment, yet do not detect duplicate waveforms, shared individuals, or conflicting licences across separate public releases. OpenPAL combines the minimal Parquet contract and task separation of MEDS, the compliance tiers of BIDS, and the separation of animals, media, and annotation sources from Camtrap DP, while preserving verbatim source labels so they can be mapped to veterinary vocabularies downstream and adding decoded signal hashing for multi-dataset reuse.

\subsection{ML Formats, Benchmarks, and Data Quality}
\label{sec:rel_ml}

General machine-learning tools focus on dataset discovery, loading, and transparent reporting. Frictionless Data Package v2 describes tabular and Parquet tables \citep{fowler2018frictionless}, MLCommons Croissant standardises JSON-LD metadata \citep{akhtar2024croissant}, Hugging Face Datasets streamlines data loading \citep{lhoest2021datasets}, and Datasheets and Data Cards structure human-readable documentation \citep{gebru2021datasheets,pushkarna2022datacards}. Within animal research, curated benchmarks such as BEBE \citep{hoffman2024bebe}, BEANS \citep{hagiwara2023beans}, and BirdSet \citep{rauch2025birdset} establish strong evaluation protocols for fixed collections. Yet metadata descriptors document files passively without verifying identical waveforms or animal-disjoint splits, while curated benchmarks target their own collections rather than arbitrary new archives.

Empirical machine-learning studies underline why automated quality checks belong directly in the data layer. Record-wise splitting inflates accuracy well above unseen-subject performance \citep{saeb2017need,kapoor2023leakage}, duplicate samples contaminate test sets and drive memorisation \citep{barz2020cifar,lee2022deduplicating}, and public repositories frequently carry inconsistent or unverified licence tags \citep{longpre2024audit}. Rather than competing with Croissant or Frictionless, OpenPAL pairs a reusable Parquet contract with executable signal, split, and licence checks, and exports Croissant metadata directly so packaged datasets work cleanly across existing tooling.

% ============================================================================
\section{The OpenPAL Specification}
\label{sec:standard}

\begin{figure*}[t]
  \centering
  \includegraphics[width=0.81\textwidth]{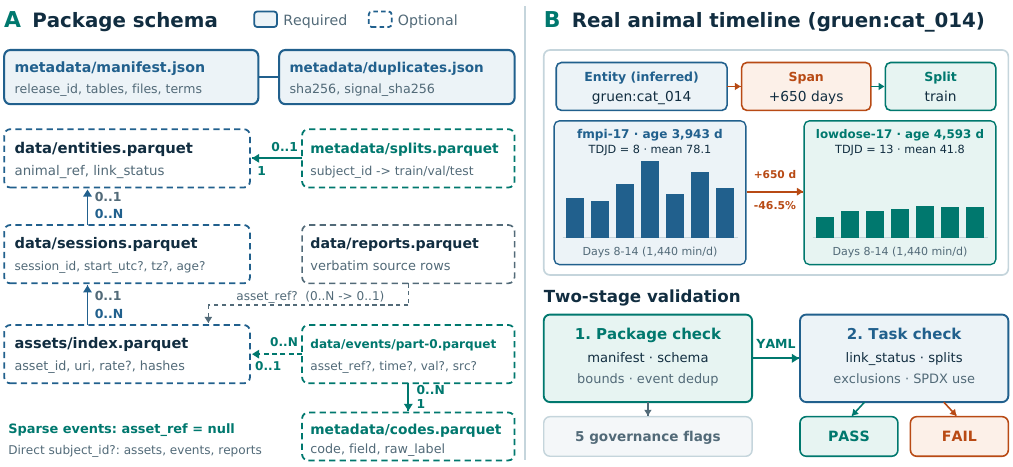}
  \vspace{-5pt}
  \caption{\textbf{OpenPAL package schema, longitudinal example, and validation flow.} \textbf{(A)} Two required JSON metadata files (solid) and seven optional Parquet tables (dashed), linking individual animals, visits, raw recordings, annotations, and split rosters. \textbf{(B)} One cat tracked across two study enrolments 650 days apart, followed by the two-stage separation between package checks and task checks.}
  \label{fig:schema}
\end{figure*}

OpenPAL defines a minimal, tiered Apache Parquet specification separating archival facts from downstream machine-learning task rules. \cref{fig:schema} visualises the relational layout, a longitudinal feline record, and two-stage validation, while \cref{tab:schema_overview} summarises the nine canonical files, with complete field rules in \cref{app:schema}.

\begin{table*}[t]
  \caption{\textbf{Overview of the nine canonical OpenPAL package files.} Tiers follow BIDS: Required (Req.), Recommended (Rec.), and Optional (Opt.), and trailing question marks denote nullable fields. Complete Arrow types and error codes appear in \cref{app:schema}.}
  \label{tab:schema_overview}
  \vskip 0.02in
  \centering
  \scriptsize
  \renewcommand{\arraystretch}{0.92}
  \setlength{\tabcolsep}{3.5pt}
  \begin{tabularx}{\textwidth}{@{}>{\raggedright\arraybackslash}p{0.23\textwidth}>{\centering\arraybackslash}p{0.055\textwidth}>{\raggedright\arraybackslash}p{0.24\textwidth}>{\raggedright\arraybackslash}X@{}}
    \toprule
    \textbf{Canonical File} & \textbf{Tier} & \textbf{Role} & \textbf{Key Fields} \\
    \midrule
    \texttt{metadata/manifest.json} & Req. & Package provenance, digests, and schema inventory & \texttt{protocol\_version}, \texttt{terms\_ref}, \texttt{rights\_provenance}, \texttt{files}, \texttt{release\_id} \\
    \texttt{metadata/duplicates.json} & Req. & Exact, signal, and conflict duplicate groups & \texttt{kind}, \texttt{value}, \texttt{records}, \texttt{across\_splits}, \texttt{conflicts} \\
    \texttt{data/entities.parquet} & Opt. & One row per linked individual animal & \texttt{subject\_id}, \texttt{animal\_ref}, \texttt{link\_status}, \texttt{evidence\_ref} \\
    \texttt{data/sessions.parquet} & Opt. & One row per recording session or clinic visit & \texttt{session\_id}, \texttt{session\_start\_utc?}, \texttt{tz\_offset\_min?}, \texttt{animal\_age\_days?}, \texttt{max\_error\_ms?} \\
    \texttt{assets/index.parquet} & Opt. & Native waveform/media index and digests & \texttt{asset\_id}, \texttt{uri}, \texttt{sample\_rate?}, \texttt{sha256}, \texttt{signal\_sha256}, \texttt{parent\_recording?} \\
    \texttt{data/events/\allowbreak part-0.parquet} & Opt. & Waveform intervals or sparse clinical records & \texttt{asset\_ref?}, \texttt{start\_offset?}, \texttt{end\_offset?}, \texttt{code}, \texttt{numeric\_value?}, \texttt{annotation\_source?} \\
    \texttt{data/reports.parquet} & Opt. & Verbatim source metadata tables & \texttt{record\_id}, \texttt{source\_locator}, \texttt{asset\_ref?}, \texttt{subject\_id?} \\
    \texttt{metadata/codes.parquet} & If ev. & Label dictionary preserving raw strings & \texttt{code}, \texttt{field}, \texttt{raw\_label} \\
    \texttt{metadata/splits.parquet} & Rec. & Canonical subject-level partition roster & \texttt{subject\_id}, \texttt{split} (\texttt{train}, \texttt{val}, \texttt{test}) \\
    \bottomrule
  \end{tabularx}
\end{table*}

\subsection{Design Principles}
\label{sec:principles}

Three structural separations govern the OpenPAL data model, directly targeting the identity, annotation, and task-eligibility gaps outlined in \cref{sec:intro}.

\paragraph{Animals are not recordings.}
Public animal collections routinely mix up media files, study visits, and individual animals. OpenPAL stores individuals, study enrolments, raw media assets, and split assignments in separate linked tables so every visit and recording from one animal stays in a single split. Because real animal rosters vary in certainty, each entity carries an explicit link status distinguishing confirmed identities, rule-inferred matches, and unresolved candidates. Downstream pipelines can therefore decide whether to trust inferred matches instead of treating them as verified IDs.

\paragraph{Signals are not labels.}
Raw sensor measurements outlast any single study's annotation scheme. OpenPAL keeps original audio and inertial files immutable alongside their physical sampling rates, frame counts, and axis order, while storing behavioural intervals and clinical measurements in a separate event table. Overlapping annotations, verbatim source labels, and annotation provenance such as human, model, or unknown sources coexist cleanly without altering the raw waveform. Researchers can therefore detect contradictory labels placed on the same recording and reuse one archived package for new downstream tasks.

\paragraph{Archival validity is not task fitness.}
An archive can be structurally intact yet unsuitable for a specific machine-learning experiment. OpenPAL separates archival integrity from declarative task checks and adopts BIDS-style compliance tiers. A compact core of manifest metadata, duplicate groups, and at least one populated table is required. Split rosters, local time-zone offsets, rights provenance, annotation sources, and decoded signal hashes are recommended, while unused modality tables remain optional. A package with unknown commercial rights or unverified animal identities remains valid for exploratory SQL queries, whereas a strict training loader rejects it automatically.

\subsection{Schema Structure and Core Mechanics}
\label{sec:mechanics}

\cref{fig:schema} illustrates how these three principles map onto concrete files, longitudinal records, and checks.

\paragraph{Relational layout.}
\cref{fig:schema}A and \cref{tab:schema_overview} trace the nine canonical package files. Two required JSON files anchor every release: the manifest records package provenance, file checksums, table schemas, and licence metadata, while the duplicate inventory records exact file matches, decoded signal matches, and label conflicts. Up to seven Parquet tables attach cleanly to this core. Entities and splits define individual animals and subject-level partitions, sessions group recordings by visit, the asset index points to immutable native media files, events and codes capture interval annotations or sparse clinical entries, and reports retain verbatim source tables. An optional parent-recording identifier is also reserved in the asset index for datasets recording clip-to-source lineage across segmented media.

\paragraph{Longitudinal time and observation completeness.}
\cref{fig:schema}B illustrates how these tables operate on a real multi-visit feline record from Gruen. One inferred cat pinned to the training split links two seven-day study enrolments recorded 650 days apart, combining continuous activity time series with asset-free sparse clinical pain scores. To accommodate diverse study designs without imposing one calendar format, sessions accept ISO-8601 timestamps, local time-zone offsets for circadian analysis, relative study days, or animal age, plus an optional cross-device clock-error bound left empty when synchrony is unverified. Waveform annotations occupy half-open time intervals bounded by asset duration, whereas sparse clinical events omit asset references and carry numeric values and units. Crucially, unobserved recording intervals remain missing values in native Parquet streams alongside explicit observation counts, preventing dropped hours from quietly turning into zeros.

\paragraph{Deterministic digests and two-stage validation.}
Every package and signal is sealed by deterministic cryptographic digests. The release digest hashes the complete manifest excluding the digest field itself, covering protocol version, namespace, source reference, species scope, licence and rights provenance, access level, warnings, table inventories, input hashes, file checksums, and time-semantics fields in compact sorted-key UTF-8 JSON. The domain-separated signal hash combines physical framing metadata including modality, sampling rate, channel count, numeric type, and axis order with decoded raw sample bytes. Unlike ordinary file checksums, it matches identical waveforms after container rewrites yet cannot match across different sampling rates, channel counts, or axis layouts. As illustrated at the bottom of \cref{fig:schema}B, these digests feed into a two-stage pipeline separating package checks from declarative task checks, which we implement in \cref{sec:implementation}.

% ============================================================================
\section{Reference Implementation and Ecosystem}
\label{sec:implementation}

We release an open-source Python toolchain under the Apache-2.0 licence. Mirroring \cref{fig:overview}, the implementation spans three layers: package and cross-dataset validation in \cref{sec:validation_impl}, declarative task definitions in \cref{sec:task_def}, and a modular ecosystem in \cref{sec:ecosystem}.

\subsection{Package and Cross-Dataset Validation}
\label{sec:validation_impl}

The package validator verifies file checksums, table schemas, foreign keys, temporal bounds, sparse clinical fields, code escaping, and exact recomputation of the duplicate inventory. Structural errors raise typed validation errors with non-zero exit codes so corrupted archives stop immediately. For every intact package, the validator reports five status flags covering animal identity, split leakage, label conflicts, commercial clearance, and the prospective parent-recording field. It also records rights provenance distinguishing verified primary repositories, declared-only licence tags, and unknown terms \citep{longpre2024audit}. Commercial clearance returns a pass only when a permissive SPDX licence is paired with verified primary provenance, defined as a licence stated by the original creators on a primary repository with a persistent ID, whereas licences that cannot be traced to the original data creators return a warning.

Single-package validation alone cannot detect shared recordings or leaked animals across independent releases. Cross-dataset validation through \texttt{openpal merge} is deliberately conservative and never guesses or invents shared animal identifiers. Instead, the merger builds a logical union without copying raw media files and matches identical recordings across packages using exact file hashes and decoded signal hashes. Once identical recordings are linked, it checks across package boundaries whether those shared signals cross split boundaries, span packages with differing commercial statuses, or attach a confirmed animal identifier from one dataset to unlinked copies in another. This deterministic signal-level check exposes cross-dataset leakage without altering either original package.

\subsection{Declarative Task Definition and Eligibility Checks}
\label{sec:task_def}

Rather than hard-coding experiment rules inside data loaders, OpenPAL lets researchers define custom machine-learning tasks in lightweight YAML files without touching archival packages. Each task file declares target datasets, input modality and sampling rate, target classes, a subject-grouped split strategy, a minimum link-certainty tier, a research or commercial use mode, and a deduplication policy. Conservative deduplication drops every member of a conflicting or cross-split group, whereas priority-preserving deduplication retains the highest-priority evaluation split from test over validation over training for identical duplicates while always dropping conflicting labels. Strict commercial tasks reject restricted non-commercial licences and declared-only warnings unless the user sets an explicit override flag. For example, a strict commercial task rejects CatMeows because its licence is non-commercial, raises a warning on any permissive licence with declared-only provenance, and passes DogMove with a verified primary CC-BY-4.0 licence. Listing~\ref{lst:workflow} illustrates the three-step workflow alongside a task YAML excerpt, and controlled pass-or-fail test cases appear in \cref{app:verification}.

\begin{figure}[t]
\begin{lstlisting}[caption={End-to-end CLI, cross-dataset merge, and PyTorch loading workflow with a custom task YAML.},label={lst:workflow}]
# 1. Validate package against a custom task YAML
openpal validate data/dm --task task.yaml --strict
# 2. Check duplicates and licences across datasets
openpal merge data/bk data/ds data/ec -o u.json
# 3. Validate once and load splits for PyTorch
splits = openpal.load_splits("data/dm", "task.yaml")

# --- task.yaml (minimal excerpt) ---
dataset: [dogmove]
input: {modality: imu, sampling_rate: 100}
split: {strategy: predefined, group_by: animal_ref,
        min_link_status: confirmed}
deduplication: {policy: keep_eval_drop_train}
use: commercial # needs verified_primary SPDX
\end{lstlisting}
\end{figure}

\subsection{Modular Ecosystem and Extensibility}
\label{sec:ecosystem}

OpenPAL is built as separated, decoupled Python modules rather than one monolithic library. Core package construction, validation, cross-dataset merging, Croissant export, and the command-line interface live in \texttt{openpal-core}. Lightweight adapters converting raw archives into archival packages live in \texttt{openpal-etl}, while single-pass validated PyTorch split loaders live in \texttt{openpal-loader}, with a thin top-level \texttt{openpal} package exposing common entry points. Because archival tables use plain Apache Parquet, external analytics engines such as DuckDB and Polars read signals and events directly without importing OpenPAL, and \texttt{openpal export-croissant} emits standard MLCommons Croissant~1.0 JSON-LD descriptors with verified file checksums and Arrow column types. Because downstream tools share one validated Parquet contract, new dataset adapters or model baselines can be added without modifying the core package.

% ============================================================================
\section{Practical Evaluation}
\label{sec:validation}

We evaluate OpenPAL across fifteen public companion-animal and livestock datasets spanning inertial sensors, bioacoustics, and clinical activity records. The evaluation moves from adoption cost and portability (\cref{sec:val_practical}) to single-dataset checks (\cref{sec:val_single}) and combining related corpora (\cref{sec:val_cross}). All observations refer to the public archive versions downloaded for this study. Overlaps and licence differences between releases may reflect deliberate design choices, such as shared source data or benchmark design, and do not bear on the conclusions of the original studies.

\subsection{Adoption Cost, Portability, and Interoperability}
\label{sec:val_practical}

A data standard only succeeds if adopting it costs less than writing custom scripts from scratch. Converting fifteen public archives across five species and three modalities brings seven wearable-sensor datasets, six bioacoustic corpora, and two clinical or activity cohorts into one schema covering 452 animals, 46,988 asset records across 46,374 distinct media files, and 52,727 events. Full dataset statistics and target classes appear in \cref{app:catalogue}. Writing adapters stays lightweight across diverse CSV, MAT, WAV, ZIP, and RData releases, requiring a median of 34 executable lines of code per dataset with a range from 9 to 134 lines. Across current asset-bearing datasets, the prospective parent-recording field remains unpopulated because upstream releases omit clip-to-source lineage.

Once converted, shared tools replace repetitive glue code at minimal runtime cost. On a controlled three-corpus canine audio workflow spanning 44,236 clips, a concise standalone script without boilerplate requires 145 lines of code, whereas calling \texttt{openpal merge} requires 37 lines, a 74.5\% reduction with identical outputs. Both scripts are released in the repository for direct inspection. Every package exports directly to MLCommons Croissant~1.0 JSON-LD with verified file checksums across 46,463 file objects, reconciled in \cref{app:verification}. On DogMove, strict validation adds 6\% runtime overhead over reading native Parquet directly, while cold-SSD validation with verified zero operating-system cache residency finishes 26,669 DogSpeak files in 6.7 to 7.2 seconds (\cref{app:runtime}).

\subsection{Single-Dataset Integrity and Split Reliability}
\label{sec:val_single}

Once a dataset follows the OpenPAL layout, each design principle from \cref{sec:principles} prevents a concrete single-dataset modelling hazard before training begins.

\begin{figure*}[t]
  \centering
  \includegraphics[width=0.75\textwidth]{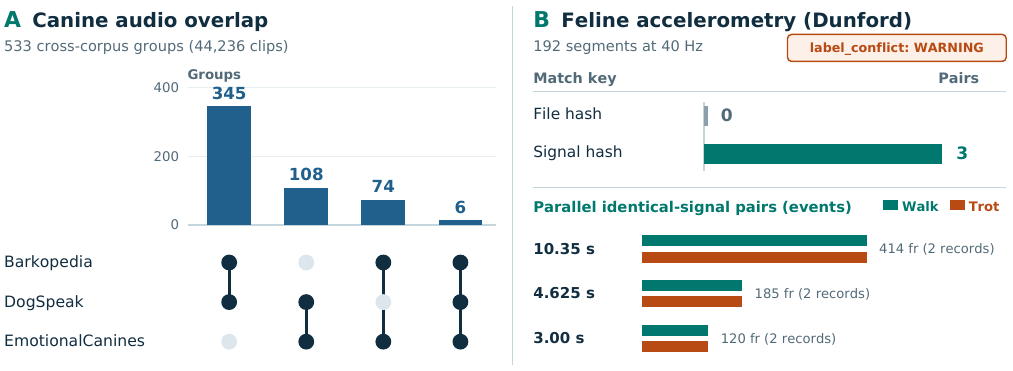}
  \vspace{-5pt}
  \caption{\textbf{Cross-dataset audio overlap and within-dataset label differences.} \textbf{(A)} Byte-identical clips shared among three related canine vocalisation corpora. \textbf{(B)} In a feline accelerometer dataset, file checksums find no duplicates, whereas signal hashing and event overlap flag three identical segment pairs with different behaviour labels.}
  \label{fig:overlap}
\end{figure*}

\paragraph{Separating signals from labels surfaces label differences.}
On 192 feline 40\,Hz accelerometer segments from Dunford \citep{dunford2024cats,dunford2024cats_data}, ordinary file checksums report zero duplicates. In contrast, OpenPAL's decoded signal hash paired with overlapping event checks automatically flags three identical waveform pairs, six segments in total, carrying different behaviour labels, namely \emph{Walk} and \emph{Trot}, which may reflect overlapping annotation windows (\cref{fig:overlap}B). Keeping raw measurements separate from labels makes these differences visible before training.

\paragraph{Separating animals from recordings enforces honest splits.}
Random clip splitting inflates accuracy well above unseen-animal performance, reproducing a known evaluation hazard \citep{saeb2017need,kapoor2023leakage,barz2020cifar} that a shared data layer should prevent by default. Across 25 repeated folds on CatMeows \citep{ludovico2020catmeows_data,ludovico2021catmeows}, assigning recordings randomly rather than grouping by cat inflates convolutional-network accuracy by 18 percentage points, rising from 48\% to 66\% with a 95\% confidence interval of 13 to 24 points. Classical baselines confirm the same gap in \cref{app:runtime}. OpenPAL does not invent group splitting, yet it makes subject-disjoint splits the verified default whenever animal rosters exist.

\begin{figure*}[t]
  \centering
  \includegraphics[width=0.75\textwidth]{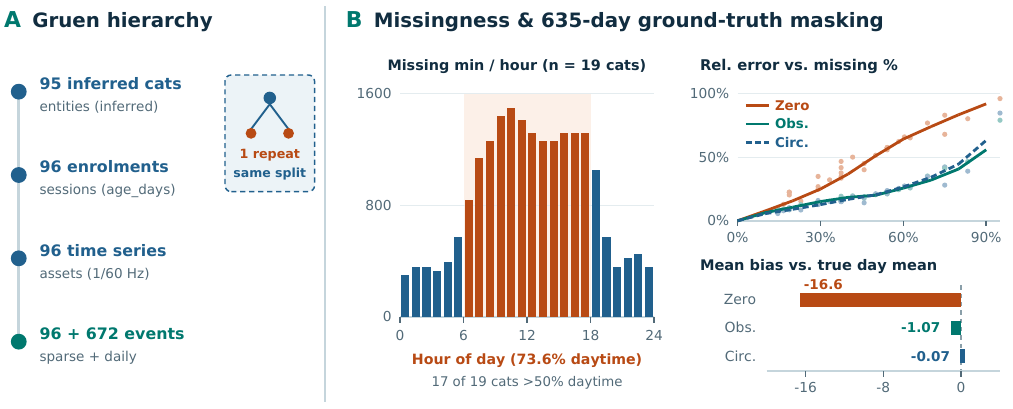}
  \vspace{-5pt}
  \caption{\textbf{Longitudinal hierarchy and missing-minute error curves in Gruen.} \textbf{(A)} Enrolments linked to inferred individual cats, keeping repeat visits in one split. \textbf{(B)} Hourly distribution of missing minutes across partial days (left), relative error across missing fractions for contiguous noon-centred sweeps (lines) and the 32 empirical masks (dots, top right), and mean signed bias relative to the true complete-day average (bottom right).}
  \label{fig:activity}
\end{figure*}

\paragraph{Preserving observation counts avoids zero-filling bias.}
In the feline degenerative joint disease (DJD) activity cohort of \citet{gruen2017catdjd,gruen2018catdjd_data}, deterministic linkage connects 96 enrolments to 95 inferred cats in \cref{fig:activity}A, while a reproducible script avoids redistributing pseudonymised crosswalks. Among partially observed days, missing minutes concentrate heavily during daytime, with 17 of 19 affected cats losing more than half of their missing time between 06:00 and 18:00 in \cref{fig:activity}B. To measure estimation error against real ground truth, we overlay the 32 empirical partial-day masks and a daytime-centred sweep removing contiguous blocks centred symmetrically on 12:00 noon onto the cohort's 635 complete days across 94 cats, assuming missingness depends on hour of day rather than unobserved activity level. For 0-indexed observed minutes $O \subseteq \{0,\dots,1439\}$, we compare three daily mean estimators:
\begin{equation}
\begin{gathered}
  \hat{\mu}_{\mathrm{zero}} = \frac{1}{1440}\!\sum_{t\in O} y_t, \qquad
  \hat{\mu}_{\mathrm{obs}} = \frac{1}{|O|}\!\sum_{t\in O} y_t, \\
  \hat{\mu}_{\mathrm{circ}} = \frac{\sum_{t\in O} y_t}{\sum_{t\in O} w^{(-c)}_{\lfloor t/60 \rfloor}},
\end{gathered}
  \label{eq:gruen_est}
\end{equation}
where $w^{(-c)}_h$ divides mean hour-$h$ activity across other cats by their overall mean. Across the 32 empirical masks, which average 45\% missingness, zero-fill relative error tracks missing fraction closely at 47\% mean error with an interquartile range of 44 to 49\%. Dividing by stored observation counts halves mean error to 22\% with an interquartile range of 18 to 26\%. Plotting error across 0 to 90\% missingness in \cref{fig:activity}B reveals a clear bias--variance trade-off. Circadian weighting lowers error below observed means under moderate missingness from 10 to 40\% and nearly removes signed bias at $-0.07$ versus $-1.07$, whereas upweighting sparse nighttime hours raises variance above 60\%.

\subsection{Combining Related Corpora}
\label{sec:val_cross}

A shared standard is most useful when separately released datasets are combined. We pooled three related public canine vocalisation corpora released by one research group across 44,236 clips (\cref{app:catalogue}). Because the corpora draw on overlapping source material, 533 groups of byte-identical clips occur in more than one corpus (\cref{fig:overlap}A). Such overlap is expected for sister releases, yet it matters whenever a pipeline trains on one corpus and evaluates on another. Related releases also declare different licences for shared clips, which \texttt{openpal merge} flags for review before pooling.

Two of the corpora do not publish individual animal identifiers, so their released splits cannot be checked for subject overlap on their own. Linking byte-identical clips to the identity-labelled corpus shows that all shared clips in the emotion corpus come from a single dog, with 99 clips in its training split and 16 in its test split. We quantify the effect of this identity overlap in a constructed four-breed classification benchmark pooling those two corpora in \cref{tab:canine_gates}. Because breed correlates tightly with individual identity, removing only exact duplicate files leaves convolutional-network accuracy on the shared dog's 16 test clips at 96\%, as thousands of its other recordings stay in training. Removing all recordings from that animal through entity filtering lowers accuracy to 46\%, a 50-point reduction whose 95\% confidence interval of 38 to 62 points reflects variability across five training seeds rather than clip sampling. Because removing that husky drops 78\% of husky training clips, lower class volume may contribute partially to the forward drop. Yet accuracy on the 84 remaining unmatched husky test clips shifts far less from file deduplication to entity filtering, moving from 33\% to 28\% for the convolutional network and rising from 36\% to 45\% for logistic regression, while the reverse-direction check in \cref{tab:canine_gates} removes only 0.6\% of training clips and still lowers shared-clip accuracy by 14 points for the convolutional network, 51 points for the random forest, and 2 points for logistic regression. Meanwhile, unseen-dog macro-F1 improves slightly and convolutional-network accuracy on the unaffected Shiba control is unchanged between unfiltered and entity-filtered training at 45.4\% versus 46.0\%. By contrast, on the emotion corpus's original three-class valence task, removing the shared clips shifts accuracy only within noise from 45.9\% to 47.4\% (\cref{app:runtime}), so the overlap does not measurably affect that benchmark.

\begin{table}[t]
  \caption{\textbf{Cross-dataset canine breed overlap results (\cref{sec:val_cross}).} Forward checks compare accuracy on the 16 test clips of the shared individual, unseen-dog 4-class macro-F1, and the \texttt{Shiba-100} control (Shiba is 2.2\% of training clips, causing RF under-prediction across all levels). Reverse checks hold out the shared individual with 99 clips in training. Full intervals appear in \cref{app:runtime}.}
  \label{tab:canine_gates}
  \vskip 0.02in
  \centering
  \scriptsize
  \renewcommand{\arraystretch}{0.92}
  \setlength{\tabcolsep}{2.2pt}
  \begin{tabularx}{\columnwidth}{@{}>{\raggedright\arraybackslash}p{0.275\columnwidth}*{3}{>{\centering\arraybackslash}X}@{}}
    \toprule
    \textbf{Filtering Level} & \textbf{2D-CNN} & \textbf{RF-200} & \textbf{LogReg} \\
    \midrule
    \multicolumn{4}{@{}l}{\textit{Forward: Shared-16 acc.\ / Unseen 4-class F1 / Shiba-100 (\%)}} \\
    Unfiltered & 100 / 44.6 / 45 & 100 / 42.8 / 5.8 & 100 / 39.6 / 66 \\
    File deduplication & 96 / 44.3 / 30 & 100 / 41.3 / 3.0 & 100 / 39.6 / 65 \\
    Entity filtering & 46 / 47.2 / 46 & 23 / 48.4 / 5.8 & 75 / 43.8 / 67 \\
    \midrule
    \multicolumn{4}{@{}l}{\textit{Reverse: Shared-99 acc.\ / 4-class F1 (before $\to$ after, \%)}} \\
    Exact-hash removal & 78$\to$63 / 46$\to$40 & 100$\to$49 / 46$\to$38 & 84$\to$82 / 47$\to$46 \\
    \bottomrule
  \end{tabularx}
\end{table}

% ============================================================================
\section{Discussion}
\label{sec:discussion}

\paragraph{Positioning OpenPAL alongside metadata standards and large language models.}
OpenPAL is designed as a durable middle layer between raw public archives and modern machine-learning workflows. Metadata descriptors such as Croissant \citep{akhtar2024croissant} and Frictionless Data Package v2 \citep{fowler2018frictionless} describe file locations and column schemas effectively, yet intentionally leave executable domain checks such as decoded waveform hashes, interval label conflicts, cross-dataset identity linking, and provenance-aware licence verification to external tools. Similarly, although large language models and coding agents can draft one-off parsers rapidly, prompting them directly over tens of thousands of raw media files is non-deterministic, expensive, and unable to guarantee byte-reproducible digests or leak-free splits. Moreover, vision-language models frequently underutilise raw physiological waveforms unless signals are structured explicitly for downstream pipelines \citep{liang2026ecgmirage}. As human clinical research experienced with MEDS \citep{mcdermott2026meds}, a compact Parquet contract solves both problems simultaneously. OpenPAL exports valid Croissant~1.0 metadata automatically for repository discovery, giving both classical pipelines and language-model workflows one verifiable substrate.

\paragraph{Practical guidance for publishing animal datasets.}
Our empirical findings in \cref{sec:validation} point directly to five low-cost practices for dataset authors. First, publish stable individual animal identifiers alongside explicit link certainty whenever identities are known or inferred. Second, include canonical subject-disjoint splits by default so downstream models evaluate on unseen animals. Third, store explicit observation counts and local time-zone offsets for any incomplete recording day rather than leaving gaps undocumented. Fourth, pair SPDX licence identifiers with clear upstream rights provenance. Fifth, publish decoded signal hashes alongside ordinary file checksums so container rewrites cannot conceal duplicate recordings or differing labels. Adopting these habits lowers the effort required to write new adapters and makes datasets straightforward to package under OpenPAL.

\paragraph{Limitations.}
Three practical boundaries qualify this initial release. First, all fifteen adapters were built by our team, so usability by researchers outside the author team has not yet been evaluated. Second, several schema capabilities remain lightly exercised on public sources. Most current archives are single-modality, the prospective parent-recording field is unpopulated, cross-device clock errors are rarely documented, and the PyTorch loader currently wraps two datasets while other corpora read directly from Parquet. Third, exact signal hashes catch container rewrites yet cannot detect lossy re-encoding, resampling, trimming, or unit conversions, so perceptual hashing and veterinary ontology mapping onto VeNom or OMOP-Vet are outside the scope of this release. Finally, three smaller downstream checks on Dunford 1D-CNN, an emotion-classification probe, and Gruen 95-cat DJD classification yielded overlapping intervals and appear as diagnostics in \cref{app:runtime}.

% ============================================================================
\section{Conclusion}
\label{sec:conclusion}

Animal health and behaviour machine learning does not suffer from a shortage of public data, but from the absence of a shared, practical data contract. By decoupling animal identities, longitudinal sessions, immutable native-rate signals, observation counts, and declarative task rules inside a lightweight Parquet ecosystem, OpenPAL makes multi-dataset reuse straightforward while surfacing duplicate waveforms, cross-dataset subject overlap, differing licences, and missing-minute biases before training.

% ============================================================================
\newpage
\section*{Ethics and Conflict of Interest}

Gruen's deterministic linkage processed medical-record numbers, cat names, and owner surnames locally from a public CC0-1.0 Dryad archive without redistributing personal data or pseudonymised crosswalks. Researchers sharing derived tables remain responsible for UK GDPR compliance and checking raw audio for incidental human speech or traceable identifiers. OpenPAL is released under the Apache-2.0 licence at \url{https://github.com/GoCollars/OpenPAL} within the GoCollars research initiative.

% ============================================================================
\section*{Impact Statement}

OpenPAL makes subject linkage, duplicate and label conflicts, observation denominators, and licence provenance machine-verifiable without redistributing third-party media. Before sharing derived artefacts, researchers should check raw audio for incidental human speech and traceable metadata identifiers and respect data-protection obligations on owner records. Standardised packaging supports reproducible research, yet never replaces veterinary review.

\begingroup
\setlength{\bibsep}{2.0pt plus 0.2ex}
\emergencystretch=2em
\bibliography{references}
\bibliographystyle{icml2026}
\endgroup

% ============================================================================
\newpage
\appendix
\crefalias{section}{appendix}
\onecolumn

\section{Normative Specification}
\label{app:schema}

This appendix formalises OpenPAL v0.1.1 (\cref{sec:standard}): schema rules, digests and timing, and commercial reuse.

\vspace{-3pt}
\subsection{Package Layout and Structural Constraints}

\cref{tab:schema} lists each canonical file, compliance tier, field constraint, and validation rule. Structural violations exit non-zero.

\begin{table}[ht!]
  \caption{\textbf{Normative package schema and validation rules for OpenPAL v0.1.1.} Compliance tiers follow BIDS: Required (Req.), Recommended (Rec.), and Optional (Opt.). Trailing question marks denote nullable fields.}
  \label{tab:schema}
  \vskip 0.01in
  \centering
  \scriptsize
  \renewcommand{\arraystretch}{0.79}
  \setlength{\tabcolsep}{2.4pt}
  \begin{tabularx}{\textwidth}{@{}>{\raggedright\arraybackslash}p{0.155\textwidth}>{\raggedright\arraybackslash}p{0.07\textwidth}>{\raggedright\arraybackslash}p{0.40\textwidth}>{\raggedright\arraybackslash}X@{}}
    \toprule
    \textbf{Canonical Path} & \textbf{Tier} & \textbf{Normative Fields and Allowed Values} & \textbf{Enforced Validation Rules} \\
    \midrule
    \texttt{metadata/\allowbreak manifest.json} & Req. & \texttt{protocol\_version} (\texttt{"0.1.1"}), \texttt{source\_namespace}, \texttt{source\_ref}, \texttt{species\_scope}, \texttt{access}, \texttt{terms\_ref} (SPDX or \texttt{unknown}), Rec.\ \texttt{rights\_provenance} (\texttt{verified\_primary}, \texttt{declared\_only}, \texttt{unknown}), \texttt{tables} ($\ge 1$ non-empty), \texttt{inputs}, \texttt{files}, \texttt{warnings}, \texttt{release\_id}. & Rejects missing required keys, empty declared tables, relative path escapes, invalid provenance labels, or release digest mismatches. \\
    \addlinespace[0.5pt]
    \texttt{metadata/\allowbreak duplicates.json} & Req. & Duplicate groups recording \texttt{kind} (\texttt{sha256}, \texttt{signal\_sha256}, \texttt{parent\_recording}), \texttt{value}, \texttt{records}, \texttt{across\_splits}, and \texttt{conflicts}. & Recomputes all groups from asset hashes, splits, asset labels, and overlapping events and rejects any discrepancy. \\
    \addlinespace[0.5pt]
    \texttt{data/\allowbreak entities.parquet} & Opt. & \texttt{record\_id} (string), \texttt{subject\_id}, \texttt{animal\_ref}, \texttt{link\_status} (\texttt{confirmed}, \texttt{inferred}, \texttt{candidate}), \texttt{evidence\_ref}. & Verifies string record IDs, unique subjects, and valid link tiers, setting the animal identity status flag. \\
    \addlinespace[0.5pt]
    \texttt{data/\allowbreak sessions.parquet} & Opt. & \texttt{session\_id}, \texttt{subject\_id?}, \texttt{session\_start\_utc?}, Rec.\ \texttt{tz\_offset\_min?} (int $[-720,840]$), \texttt{relative\_day?}, \texttt{animal\_age\_days?}, \texttt{max\_error\_ms?}. & Verifies unique sessions, valid ISO-8601 timestamps, finite numeric values, and valid time-zone offsets. \\
    \addlinespace[0.5pt]
    \texttt{assets/\allowbreak index.parquet} & Opt. & \texttt{asset\_id}, \texttt{uri} (relative), \texttt{modality}, \texttt{frames} (int64), \texttt{sample\_rate?}, \texttt{sha256}, Rec.\ \texttt{signal\_sha256}, \texttt{axes?}, \texttt{subject\_id?}, \texttt{session\_id?}, \texttt{source\_split?}, \texttt{labels\_json?}, \texttt{parent\_recording?}. & Verifies unique asset IDs, file checksums, and foreign keys. Signal hashes combine physical framing metadata with decoded sample bytes. \\
    \addlinespace[0.5pt]
    \texttt{data/\allowbreak events/\allowbreak part-0.parquet} & Opt. & \texttt{event\_id}, \texttt{asset\_ref?}, \texttt{subject\_id}, \texttt{session\_id?}, \texttt{start\_offset?}, \texttt{end\_offset?}, \texttt{code}, \texttt{event\_time\_utc?}, \texttt{tz\_offset\_min?}, \texttt{numeric\_value?}, \texttt{unit?}, \texttt{observed\_minutes?}, Rec.\ \texttt{annotation\_source?} (\texttt{human}, \texttt{model}, \texttt{unknown}). & Checks waveform bounds $[t_0,t_1) \subseteq [0,\mathrm{frames}/\mathrm{rate}+10^{-8}]$, non-negative \texttt{observed\_minutes} bounded by interval duration, and sparse timestamps, units, and annotation source when \texttt{asset\_ref=null}. \\
    \addlinespace[0.5pt]
    \texttt{data/\allowbreak reports.parquet} & Opt. & Verbatim source metadata rows with nullable \texttt{asset\_ref} and \texttt{subject\_id}. & Verifies that non-null foreign keys resolve in \texttt{assets} or \texttt{entities}. \\
    \addlinespace[0.5pt]
    \texttt{metadata/\allowbreak codes.parquet} & If events & \texttt{code} (\texttt{field/raw\_label}), \texttt{field} (no \texttt{/}), \texttt{raw\_label} (verbatim string). & Disallows slashes inside \texttt{field} and rejects events referencing unregistered codes. \\
    \addlinespace[0.5pt]
    \texttt{metadata/\allowbreak splits.parquet} & Rec. & \texttt{subject\_id} (string), \texttt{split} (\texttt{train}, \texttt{val}, \texttt{test}). & Verifies unique confirmed or inferred subjects. Strict task checks enforce link certainty, deduplication, and licence rules. \\
    \bottomrule
  \end{tabularx}
\end{table}

\vspace{-4pt}
\subsection{Content Digests and Time Conventions}

Structural validity ensures that tables link cleanly, yet reproducible multi-study reuse also requires deterministic rules for sealing immutable content and interpreting local recording times. Every OpenPAL v0.1.1 release identifier hashes all manifest fields except \texttt{release\_id} itself using compact sorted-key UTF-8 JSON without whitespace over string, integer, boolean, and null values. For decoded signal hashes, the validator prefixes decoded sample bytes with a domain-separated header recording the format tag, modality, sampling rate (or \texttt{null} when irregular), channel count, sample type, and comma-joined axis order. Audio payloads use little-endian interleaved 16-bit PCM samples, and inertial payloads use little-endian 64-bit floating-point arrays. To support circadian analyses alongside UTC timestamps or relative days, local time-zone offsets (\texttt{tz\_offset\_min}) accept integer minutes from $-720$ to $+840$.

\vspace{-4pt}
\subsection{Commercial Licence Classification}

While package layout and content digests guarantee archival integrity, downstream machine-learning reuse requires explicit rules mapping archival licence metadata onto task eligibility. \texttt{rights\_provenance} is set to \texttt{verified\_primary} only when the original dataset creators state a standard SPDX licence directly on a primary repository carrying a persistent identifier (such as DogMove's CC-BY-4.0 release on Zenodo and Data in Brief), whereas releases whose licence cannot be traced to the original creators receive \texttt{declared\_only}. Eight permissive SPDX identifiers (\texttt{CC0-1.0}, \texttt{CC-BY-4.0}, \texttt{CC-BY-SA-4.0}, \texttt{MIT}, \texttt{Apache-2.0}, \texttt{BSD-2-Clause}, \texttt{BSD-3-Clause}, and \texttt{BSD-3-Clause-Clear}) return \texttt{PASS} only with \texttt{verified\_primary} provenance and return \texttt{WARNING} with \texttt{declared\_only} or \texttt{unknown} provenance, blocking strict commercial tasks unless explicitly overridden. Unqualified labels such as bare \texttt{BSD} return \texttt{UNKNOWN}, whereas non-commercial licences always return \texttt{RESTRICTED}. \cref{app:verification} verifies these boundaries.

\FloatBarrier
\newpage

% ============================================================================
\section{Toolchain Verification and Interoperability}
\label{app:verification}

Building on \cref{app:schema}, this appendix documents the \cref{sec:implementation} toolchain: the task YAML schema, controlled validation tests, and Croissant~1.0 file reconciliation.

\subsection{Declarative Task Configuration}

Listing~\ref{lst:workflow} (\cref{sec:task_def}) shows the core CLI and loader calls. Below is the complete task YAML schema covering modality, target labels, split certainty, deduplication, and provenance:
\begin{lstlisting}
task: cat_context
version: "1.0"
dataset: [catmeows]
input: {modality: audio, sampling_rate: 8000}
target: {type: classification, label: context, classes: [brushing, waiting for food, isolation]}
split: {strategy: predefined, group_by: animal_ref, min_link_status: confirmed}
deduplication: {policy: keep_eval_drop_train}   # or drop_cross_split_and_conflicts
use: research                                   # or commercial
allow_declared_only_rights: false               # explicit override for commercial WARNING
\end{lstlisting}

\subsection{Controlled Validation Boundary Tests}

To verify that package checks and task rules enforce the boundaries in \cref{app:schema} and above, \cref{tab:tests_app} summarises seven controlled tests spanning structural bounds, signal conflicts, and licence screening.

\begin{table}[ht!]
  \caption{\textbf{Controlled pass/fail validation boundary tests.} Cases~1--4 and 6 run on synthetic fixtures, while Cases~5 and 7 run directly on packaged public datasets.}
  \label{tab:tests_app}
  \vskip 0.02in
  \centering
  \scriptsize
  \renewcommand{\arraystretch}{0.92}
  \setlength{\tabcolsep}{3.0pt}
  \begin{tabularx}{\textwidth}{@{}>{\raggedright\arraybackslash}p{0.18\textwidth}>{\raggedright\arraybackslash}p{0.25\textwidth}>{\raggedright\arraybackslash}p{0.15\textwidth}>{\centering\arraybackslash}p{0.10\textwidth}>{\raggedright\arraybackslash}X@{}}
    \toprule
    \textbf{Test Condition} & \textbf{Input Fixture or Package} & \textbf{Status Flag} & \textbf{Task Check} & \textbf{Enforced Boundary} \\
    \midrule
    1.\ Minimal valid & 3 distinct WAVs, 1/1/1 split & All PASS & PASS & Valid package and research task \\
    2.\ Event past end & \texttt{end\_offset} 0.25\,s $>$ 0.10\,s WAV & Structural error & Blocked & Event interval exceeds audio duration, non-zero exit \\
    3.\ \emph{Walk}/\emph{Trot} overlap & Identical IMU, opposing events & Conflict WARNING & FAIL & Event overlap flags and drops both segments \\
    4.\ Cross-split duplicate & Shared WAV in train and val & Leakage FAIL & FAIL / PASS & Conservative drops both, priority keeps val \\
    5.\ Non-commercial block & CatMeows (CC-BY-NC-4.0) & RESTRICTED & PASS / FAIL & Research passes, commercial blocked \\
    6.\ Declared-only block & Synthetic package (MIT, declared-only) & Commercial WARNING & FAIL / PASS & Blocked by default, passes only with override \\
    7.\ Verified commercial & DogMove (CC-BY-4.0, verified primary) & Commercial PASS & PASS / PASS & Both research and commercial tasks pass \\
    \bottomrule
  \end{tabularx}
\end{table}

\subsection{Croissant~1.0 File Reconciliation}

Once packages pass validation, \texttt{openpal export-croissant} exports them directly for external discovery without losing file-level accountability. Across all fifteen packaged datasets, export produces 46,463 Croissant file objects whose checksums match the underlying archive files. This count reconciles exactly with the 46,988 asset index rows: 46,374 distinct media files account for all 46,988 rows because 614 duplicate rows reference shared media paths, alongside 67 Parquet tables, 15 duplicate inventories, and 7 auxiliary files retained in ADTB. The manifest file itself is excluded from self-hashing. \cref{app:catalogue} details the fifteen packaged datasets behind these counts.

\FloatBarrier
\newpage

% ============================================================================
\section{Supported Public Datasets}
\label{app:catalogue}

To ground the practical evaluation in \cref{sec:val_practical}, this appendix summarises all fifteen public companion-animal and livestock datasets packaged under OpenPAL. Together they span five species and three research domains: seven wearable inertial-sensor datasets, six bioacoustic corpora, and two clinical or activity cohorts. Each dataset's original task targets and class names are stored unchanged in \texttt{metadata/codes.parquet} rather than mapped into one fixed label set.

\begin{table}[ht!]
  \caption{\textbf{Statistics, task targets, licensing, and packaging notes across the fifteen public datasets packaged under OpenPAL.} Dashes (\no) mark datasets without individual animal rosters or without raw waveform files (Ataxia stores 156 sparse clinical events). Asset counts report asset index rows (46,988 across 46,374 distinct media files, reconciled in \cref{app:verification}). Asterisk ($*$) indicates rule-inferred linkage in Gruen (96 enrolments across 95 cats).}
  \label{tab:catalogue}
  \vskip 0.02in
  \centering
  \scriptsize
  \renewcommand{\arraystretch}{0.91}
  \setlength{\tabcolsep}{2.6pt}
  \begin{tabularx}{\textwidth}{@{}>{\raggedright\arraybackslash}p{0.175\textwidth}>{\raggedright\arraybackslash}p{0.145\textwidth}>{\raggedleft\arraybackslash}p{0.085\textwidth}>{\raggedright\arraybackslash}p{0.235\textwidth}>{\raggedright\arraybackslash}p{0.125\textwidth}>{\raggedright\arraybackslash}X@{}}
    \toprule
    \textbf{Dataset} & \textbf{Species \& Modality} & \textbf{Animals / Assets} & \textbf{Task \& Target Classes} & \textbf{Splits / Licence} & \textbf{Packaging Notes} \\
    \midrule
    DogMove \citep{vehkaoja2022dogmove} & Dog, 100\,Hz IMU & 45 / 62 & 7 target behaviours (19 unique labels incl.\ 2 sync markers, 54 codes across 5 fields) & Subject / CC-BY-4.0 & Clean, verified commercial pass \\
    ADTB \citep{marcato2023adtb} & Dog, IMU + physiology & 102 / 1,431 & Multi-device monitoring (no event labels) & None / CC-BY-4.0 & No released splits, clock offset not reported \\
    Dunford \citep{dunford2024cats_data} & Cat, 40\,Hz IMU & 9 / 192 & 7 behaviours (Feed, Groom, Rest, Walk, Trot, etc.) & Subject / CC0-1.0 & 3 identical segment pairs with different labels \\
    PurrBuddy \citep{sampson2025purrbuddy} & Cat, 104\,Hz IMU & 1 / 5 & 36 mixed-case behaviour labels & None / Unknown & Single animal, licence not stated \\
    Caprine \citep{kamminga2018caprine,kamminga2017caprine_data} & Goat/sheep, 200\,Hz IMU & 6 / 6 & 9 behaviours (grazing, lying, running, etc.) & Subject / CC0-1.0 & Clean, verified commercial pass \\
    Holstein \citep{moralesvargas2025holstein} & Cattle, 10\,Hz IMU & 10 / 441 & 12 behaviours (Grazing, Drinking, Walking, etc.) & None / Unknown & No released splits, licence not stated \\
    Japanese Black \citep{ito2022japaneseblack} & Cattle, 25\,Hz IMU & 6 / 6 & 14 ethogram codes (ATT, GRZ, MOV, RES, etc.) & None / Unknown & No released splits, licence not stated \\
    \midrule
    CatMeows \citep{ludovico2020catmeows_data} & Cat, 8\,kHz audio & 21 / 440 & 3 contexts (brushing, isolation, waiting for food) & Subject / CC-BY-NC & Non-commercial licence \\
    CatMeows Extras \citep{ludovico2020catmeows_data} & Cat, 8\,kHz audio & \no / 43 & Unlabelled auxiliary cat vocalisations & None / CC-BY-NC & Unlinked extra clips \\
    Dog Play Pant \citep{cuaya2026dogplaypant} & Dog, 48\,kHz audio & 17 / 30 & 11 call types (Bark/yelp, Growl, Pant, Whine, etc.) & None / Mixed BY/NC & Two licence variants stated \\
    EmotionalCanines \citep{dang2025emotionalcanines} & Dog, 16\,kHz audio & \no / 1,400 & 3 arousal and 3 valence classes (husky, shiba) & Upstream / BY-NC-SA & No individual IDs, overlaps related corpora \\
    Barkopedia \citep{barkopedia2025data} & Dog, 16\,kHz audio & \no / 16,100 & 21 activities and 26 recording environments & Upstream / MIT & No individual IDs, overlaps related corpora \\
    DogSpeak \citep{lekhak2025dogspeak} & Dog, 16\,kHz audio & 62 / 26,736 & Dog identity, breed, and sex metadata & None / BY-NC-SA & Individual IDs, overlaps related corpora \\
    \midrule
    Ataxia \citep{engelsman2022ataxia} & Dog, clinical table & 78 / \no & 2 clinical groups and 6 neurological diseases & None / CC-BY-4.0 & Sparse clinical baseline only \\
    Gruen \citep{gruen2018catdjd_data} & Cat, $\tfrac{1}{60}$\,Hz activity & 95$^*$ / 96 & DJD vs.\ control status and daily activity counts & Subject / CC0-1.0 & Inferred IDs (1 repeat), daytime gaps \\
    \bottomrule
  \end{tabularx}
\end{table}

Three practical patterns stand out across \cref{tab:catalogue}. First, only five of the fifteen archives ship with canonical subject-disjoint splits, while the remaining ten either provide no splits or use upstream splits without verified animal rosters. Second, five datasets have licence terms that are absent, mixed, or not stated by the original creators, which OpenPAL surfaces before commercial use. Third, target tasks range from three-class vocal contexts to thirty-six-class behavioural labels and multi-tier ethograms with mixed capitalisation and inconsistent naming, underscoring why OpenPAL preserves source labels verbatim and leaves ontology alignment to downstream layers. \cref{app:runtime} reports runtime benchmarks, statistical tests, and protocols.

\FloatBarrier
\newpage

% ============================================================================
\section{Benchmarks, Statistical Results, and Training Protocols}
\label{app:runtime}

This appendix supports \cref{sec:validation}: runtime benchmarks, statistical tests, exploratory checks, and protocols.

\vspace{-4pt}
\subsection{Engineering Effort and Runtime Benchmarks}

Supporting \cref{sec:val_practical}, the fifteen dataset adapters span 9 to 134 executable lines of code (median 34, mean 52.3, 750 unique lines, or 851 including a shared Gruen helper). On the three-corpus canine audio comparison across 44,236 clips (computing manifests, file and signal hashes, cross-corpus duplicates, split overlaps, and differing licence declarations), a standalone script takes 145 lines (131 core, 9.68\,s) versus 37 lines using \texttt{openpal merge} (23 core, 6.26\,s verified or 0.49\,s cached), a 74.5\% total and 82.4\% core reduction with identical JSON outputs (14 shared formatting lines each). Packaged releases occupy 9.22\,GiB (14.14\,MiB or 0.15\% metadata, 0.82$\times$ uncompressed raw files).

All timings ran on an Apple M3 Max (128\,GiB RAM, macOS~27.3, NVMe SSD), using byte-identical uncached copies at verified 0\% OS cache residency for direct uncached reads and cold first passes (\cref{tab:runtime}).

\begin{table}[ht!]
  \caption{\textbf{Warm-cache, verified cold-SSD (0\% OS cache), native-Parquet overhead, and scaling benchmarks.} Reported as median \texttt{[Q1, Q3]} milliseconds alongside peak memory (MiB) or throughput (MiB/s).}
  \label{tab:runtime}
  \vskip 0.01in
  \centering
  \scriptsize
  \renewcommand{\arraystretch}{0.83}
  \setlength{\tabcolsep}{3.0pt}
  \begin{tabularx}{\textwidth}{@{}>{\raggedright\arraybackslash}p{0.125\textwidth}>{\raggedright\arraybackslash}X>{\raggedleft\arraybackslash}p{0.23\textwidth}>{\raggedleft\arraybackslash}p{0.155\textwidth}@{}}
    \toprule
    \textbf{Dataset} & \textbf{Operation and Cache Condition} & \textbf{Median [Q1, Q3] (ms)} & \textbf{Memory / Speed} \\
    \midrule
    CatMeows & Three separate \texttt{load\_dataset} vs.\ single-pass \texttt{load\_splits} (warm) & 257.88 $\to$ 110.70 (2.33$\times$) & 72.0\,MiB \\
    DogMove & OpenPAL vs.\ identical native Parquet (no validation, warm, 16,461 win.) & 2,842.97 vs.\ 2,671.50 (+6.4\%) & 935.3 vs.\ 940.3\,MiB \\
    DogMove & Warm cache / uncached direct / cold first pass (285.3\,MiB) & 165.6 / 407.5 / 221.8 & 1,723 / 700 / 1,286\,MiB/s \\
    Barkopedia & Warm cache / uncached direct / cold first pass (15,599 files, 817.4\,MiB) & 1,599.7 / 3,910.8 / 3,980.1 & 511 / 209 / 205\,MiB/s \\
    DogSpeak & Warm cache / uncached direct / cold first pass (26,669 files, 1,346.7\,MiB) & 2,430.4 / 7,157.1 / 6,723.4 & 554 / 188 / 200\,MiB/s \\
    All 15 pkgs & Sequential warm validation sweep (46,988 assets, 52,727 events, 9.22\,GiB) & 8,624.67 [8,616.55, 8,626.19] & 367.9\,MiB \\
    \bottomrule
  \end{tabularx}
\end{table}

\vspace{-4pt}
\subsection{Full Statistical Results for Main Findings}

\cref{tab:full_stats} summarises all confidence intervals and hypothesis tests supporting \cref{sec:val_single,sec:val_cross}. For \emph{CatMeows} (\cref{tab:full_stats}a), 5$\times$5 folds cover 21 cats and 440 clips loaded via \texttt{openpal.load\_splits}. For \emph{Gruen} (\cref{tab:full_stats}b), the CC0-1.0 Dryad archive contains 96 enrolments (24 FMPI, 57 Low-Dose, 15 Normal across days 8--14) linked to 95 inferred cats (\texttt{animal\_age\_days} 377--7,769, versus 98 reported upstream), with 635 complete days, 5 empty days, and 32 partial days across 19 cats (18 DJD, 1 control, 20,910 missing minutes, mean 45.38\%). Among these 19 cats, 17 lose over half of their missing minutes between 06:00 and 18:00 (per-cat median 85.7\%, IQR $[74.4, 92.3]\%$, exact two-sided Wilcoxon $W=3.0$, $p=1.91\times 10^{-5}$, 73.6\% overall). The daytime-centred sweep (\cref{fig:activity}B) drops contiguous blocks covering 0--90\% centred symmetrically on 12:00 noon (minute 720, removing $[720-\lfloor m/2\rfloor,\, 720-\lfloor m/2\rfloor+m)$ for $m$ missing minutes), where circadian weighting lowers relative error at 10--40\% (16.9\% vs.\ 18.5\% at 40\%) with bias $\le 0.24$ counts/min up to 90\%, while observed means show lower variance at 60--90\% (55.9\% vs.\ 63.3\% at 90\%, bias $-7.32$).

For the \emph{canine audio union} (\cref{tab:full_stats}c), pooling Barkopedia (16,100 clips), DogSpeak (26,736), and EmotionalCanines (1,400) via \texttt{openpal merge} finds 533 mutually exclusive duplicate groups (345 Barkopedia--DogSpeak, 108 DogSpeak--EmotionalCanines, 74 Barkopedia--EmotionalCanines, 6 all three), with 425 (79.7\%) spanning declared \texttt{MIT} and \texttt{CC-BY-NC-SA-4.0}. Overall, 29 of 200 EmotionalCanines test clips (14.5\%) appear in DogSpeak (16) or Barkopedia (13). Joining DogSpeak's 62 confirmed IDs links all 115 EmotionalCanines matches to one husky (\texttt{dogspeak/dog\_8}, 99 train and 16 test clips, 16\% of husky test) and links 366 Barkopedia clips to 7 DogSpeak dogs (5 across train and test, 4 across train and validation spanning 15 of 500 validation clips). On 28,136 pooled DogSpeak and EmotionalCanines clips (unfiltered train counts: 5,622 chihuahua, 5,631 German shepherd, 11,336 husky, 510 shiba across 5 seeds 42--46), forward entity filtering removes 8,830 of 11,319 husky training clips (78.0\%, leaving 2,489), whereas reverse overlap removes 99 exact clips (0.62\% of training).

\begin{table}[ht!]
  \vspace{-3pt}
  \caption{\textbf{Full statistical results supporting \cref{sec:val_single,sec:val_cross}.} Subtables report (a)~CatMeows 25-fold repeated CV (random minus subject-disjoint), (b)~Gruen 635-day masking across 20,320 trials ($n=94$ cats, \cref{eq:gruen_est}, leave-one-cat-out circadian weights), and (c)~cross-dataset canine 4-breed overlap and controls (U~=~unfiltered, D~=~file deduplication, E~=~entity filtering, $t$~=~paired $t$-test, $W$~=~Wilcoxon, McN~=~McNemar).}
  \label{tab:full_stats}
  \vskip 0.03in
  \centering
  \scriptsize
  \renewcommand{\arraystretch}{0.94}
  \setlength{\tabcolsep}{2.2pt}

  \noindent\textbf{(a) CatMeows 25-fold repeated CV (subject-disjoint $\to$ random stratification, \%)}
  \vspace{2pt}
  \begin{tabularx}{\textwidth}{@{}>{\raggedright\arraybackslash}p{0.066\textwidth}>{\raggedright\arraybackslash}p{0.194\textwidth}>{\raggedright\arraybackslash}p{0.270\textwidth}>{\raggedright\arraybackslash}p{0.204\textwidth}>{\raggedright\arraybackslash}X@{}}
    \toprule
    \textbf{Model} & \textbf{Accuracy (Disjoint $\to$ Rand.)} & \textbf{Acc.\ $\Delta$ [95\% CI] ($t$ / $W$ $p$)} & \textbf{Macro-F1 (Disjoint $\to$ Rand.)} & \textbf{F1 $\Delta$ [95\% CI] (paired $t$ $p$)} \\
    \midrule
    2D-CNN & $47.72\pm 12.07 \to 66.09\pm 4.21$ & $+18.37$ $[12.91, 23.82]$ ($3.47\text{e-}7$ / $3.88\text{e-}5$) & $41.72\pm 11.40 \to 60.38\pm 4.10$ & $+18.66$ $[13.74, 23.57]$ ($4.55\text{e-}8$) \\
    RF-200 & $52.28\pm 11.37 \to 71.91\pm 4.05$ & $+19.63$ $[15.20, 24.07]$ ($2.79\text{e-}9$ / $1.79\text{e-}7$) & $43.41\pm 8.58 \to 66.21\pm 5.06$ & $+22.80$ $[18.87, 26.72]$ ($1.27\text{e-}11$) \\
    LogReg & $44.88\pm 9.83 \to 66.41\pm 4.65$ & $+21.53$ $[16.58, 26.49]$ ($3.93\text{e-}9$ / $2.25\text{e-}5$) & $40.40\pm 8.66 \to 60.85\pm 5.48$ & $+20.45$ $[16.07, 24.83]$ ($9.90\text{e-}10$) \\
    \bottomrule
  \end{tabularx}

  \vspace{6pt}
  \noindent\textbf{(b) Gruen 635-day ground-truth masking across 32 empirical partial-day masks ($n=94$ cats)}
  \vspace{2pt}
  \begin{tabularx}{\textwidth}{@{}>{\raggedright\arraybackslash}p{0.118\textwidth}>{\raggedright\arraybackslash}p{0.196\textwidth}>{\raggedright\arraybackslash}p{0.156\textwidth}>{\raggedleft\arraybackslash}p{0.080\textwidth}@{\hspace{8pt}}>{\raggedright\arraybackslash}X@{}}
    \toprule
    \textbf{Estimator} & \textbf{Mean MAE (Median [IQR])} & \textbf{Rel.\ Error [IQR]} & \textbf{Mean Bias} & \textbf{Paired Comparison} \\
    \midrule
    Zero-fill & $16.60$ ($14.68$ $[9.86, 19.50]$) & $46.56\%$ $[44.08, 49.02]$ & $-16.60$ & Baseline \\
    Observed mean & $7.83$ ($6.86$ $[4.78, 10.37]$) & $22.40\%$ $[18.15, 25.59]$ & $-1.07$ & $-52.8\%$ vs.\ zero (93/94 cats, $W$ $p=3.93\text{e-}17$) \\
    Circadian & $7.51$ ($6.38$ $[4.58, 9.70]$) & $21.48\%$ $[17.30, 23.84]$ & $-0.07$ & $\Delta=-0.33$ $[-0.55,-0.09]$ vs.\ obs.\ (66/94, $W$ $p=4.84\text{e-}5$, 18/32 masks $p=0.262$) \\
    \bottomrule
  \end{tabularx}

  \vspace{6pt}
  \noindent\textbf{(c) Cross-dataset canine four-breed overlap and controls (5 seeds, DogSpeak + EmotionalCanines, \%)}
  \vspace{2pt}
  \begin{tabularx}{\textwidth}{@{}>{\raggedright\arraybackslash}p{0.214\textwidth}>{\raggedright\arraybackslash}p{0.326\textwidth}>{\raggedright\arraybackslash}p{0.240\textwidth}>{\raggedright\arraybackslash}X@{}}
    \toprule
    \textbf{Evaluation Slice \& Comparison} & \textbf{2D-CNN} & \textbf{RF-200} & \textbf{LogReg} \\
    \midrule
    Fwd Shared-16 (U / D / E) & $100$ / $96.25\pm 5.59$ / $46.25\pm 9.48$ & $100$ / $100$ / $22.50\pm 3.42$ & $100$ / $100$ / $75.0$ \\
    Fwd Shared-16 drop (D $\to$ E) & $50.00$ $[37.73, 62.27]$ ($t$ $3.48\text{e-}4$, McN $1.96\text{e-}11$) & $77.50$ $[73.25, 81.75]$ ($t$ $9.11\text{e-}7$) & $25.00$ \\
    Fwd Shared-16 drop (U $\to$ E) & $53.75$ $[41.98, 65.52]$ ($t$ $2.23\text{e-}4$, McN $2.27\text{e-}13$) & $77.50$ & $25.00$ \\
    \addlinespace[2.5pt]
    Fwd Husky-84 (U/D/E, D$\to$E) & $45.24$ / $33.10$ / $28.33$ ($-4.8$) & $37.14$ / $38.10$ / $31.43$ ($-6.7$) & $35.71$ / $35.71$ / $45.24$ ($+9.5$) \\
    Fwd Unseen 4-class F1 (U/D $\to$ E) & $44.64$ / $44.29 \to 47.18$ & $42.76$ / $41.32 \to 48.40$ & $39.63$ / $39.59 \to 43.83$ \\
    Fwd Shiba-100 control (2.2\% train) & $45.4$ / $29.6$ / $46.0$ (U vs.\ E $p=0.942$, D $p=0.198$) & $5.8$ / $3.0$ / $5.8$ (class imbalance) & $65.6$ / $65.0$ / $67.2$ \\
    \addlinespace[2.5pt]
    Rev 4-class F1 (0.62\% train drop) & $45.72 \to 40.10$ ($p=0.046$, 5/5 seeds) & $46.24 \to 37.79$ ($p=3.40\text{e-}5$, acc.\ $65.1\to 46.0$) & $46.72 \to 46.43$ ($p=1.82\text{e-}4$) \\
    Rev Shared-99 acc.\ (before $\to$ after) & $77.58 \to 63.23$ (McN $p=3.21\text{e-}14$) & $100.0 \to 49.09$ (McN $p=2.76\text{e-}76$) & $84.04 \to 81.82$ \\
    \bottomrule
  \end{tabularx}
\end{table}

\FloatBarrier

\vspace{-4pt}
\subsection{Exploratory Small-Sample Diagnostics}

\cref{tab:diagnostics} summarises three smaller downstream checks whose results fell within overlapping confidence intervals.

\begin{table}[ht!]
  \vspace{-4pt}
  \caption{\textbf{Exploratory small-sample downstream checks with overlapping confidence intervals.} All three experiments are reported transparently as non-significant diagnostics.}
  \label{tab:diagnostics}
  \vskip 0.02in
  \centering
  \scriptsize
  \renewcommand{\arraystretch}{0.92}
  \setlength{\tabcolsep}{2.6pt}
  \begin{tabularx}{\textwidth}{@{}>{\raggedright\arraybackslash}p{0.20\textwidth}>{\raggedright\arraybackslash}p{0.25\textwidth}>{\raggedright\arraybackslash}p{0.31\textwidth}>{\raggedright\arraybackslash}X@{}}
    \toprule
    \textbf{Dataset \& Model} & \textbf{Evaluated Comparison} & \textbf{Observed Metric (Unfiltered vs.\ Filtered)} & \textbf{Statistical Outcome} \\
    \midrule
    Dunford 1D-CNN (5 seeds, $n=46$ test) & Excluding 6 differing \emph{Walk}/\emph{Trot} rows & 7-class macro-F1 $35.1\pm 5.5\%$ vs.\ $34.7\pm 6.5\%$, val+test \emph{Trot} recall ($n=4$): 3/20 vs.\ 6/20 & Overlapping CIs (Fisher $p=0.45$, test \emph{Trot} $n=1$: 0/5 vs.\ 2/5, $p=0.44$) \\
    \addlinespace[3pt]
    EmotionalCanines 2D-CNN (5 seeds, valence) & Excluding shared or differing clips on upstream split & Clean-196 acc.\ $45.9\pm 3.5\%$ vs.\ $47.4\pm 4.0\%$, probe \texttt{shiba\_test\_00039}: 0/5 vs.\ 3/5 seeds & Not statistically significant (probe Fisher $p=0.17$) \\
    \addlinespace[3pt]
    Gruen DJD classification ($n=80$ DJD, $15$ ctrl) & Zero-fill vs.\ observed vs.\ circadian features & Hedges' $g$: $0.124$ $[-0.43,0.68]$, $0.030$ $[-0.52,0.58]$, $0.025$ $[-0.53,0.58]$ & All CIs cross zero (Mann-Whitney $p\ge 0.335$), 5-fold AUROC at chance (LR $0.38$--$0.50$, RF $0.49$--$0.52$) \\
    \bottomrule
  \end{tabularx}
\end{table}

\vspace{-4pt}
\subsection{Model Architectures and Training Protocols}

All neural runs executed on Apple M3 Max MPS (PyTorch~2.15.0, seeds 42--46, no augmentation). \emph{CatMeows} and the \emph{DogSpeak--EmotionalCanines four-breed union} used a three-block 2D Log-Mel CNN (38.7k params: \texttt{Conv2d(1$\to$24$\to$48$\to$64)}, masked \texttt{BatchNorm2d}, ReLU, \texttt{MaxPool2d(2)}, masked global average pooling, linear head) on 40-bin Slaney log-Mel spectrograms (\texttt{n\_fft=512}, \texttt{hop=160}, per-bin train z-score). Models trained with class-weighted cross-entropy, cosine decay, and best validation macro-F1 checkpointing via AdamW for 40 epochs (\texttt{lr=1e-3}) on CatMeows and 15 epochs (\texttt{lr=2e-3}, length-bucketed batch~256) on the canine union. Balanced Random Forest (200 trees) and balanced Logistic Regression used 55 summary features from the same spectrograms. \emph{Dunford} (Parquet) used a three-block dilated 1D-CNN (32.0k params: \texttt{Conv1d(3$\to$32$\to$64$\to$64, k=5, d=1,2,4)}, trained for 60 epochs with AdamW \texttt{lr=1e-3} and per-channel training z-score normalisation).

\end{document}